\documentclass{article} 
\usepackage{iclr2027_conference,times}

\usepackage{hyperref}
\usepackage{url}
\usepackage{multirow}
\usepackage{tabularx,array}
\usepackage{subcaption}
\usepackage{epstopdf}
\usepackage{amssymb}
\usepackage{amsmath}
\usepackage{booktabs}
\usepackage{newfloat}
\usepackage{listings}
\usepackage{algorithm}
\usepackage{algorithmic}
\usepackage{graphicx} 
\usepackage{caption}
\usepackage{natbib}
\usepackage{tcolorbox}
\tcbuselibrary{breakable,skins}
\newtcolorbox{promptbox}[1][]{
  breakable,
  enhanced,
  colback=gray!5,
  colframe=gray,
  colbacktitle=gray,
  boxrule=1pt,
  arc=2pt,
  left=6pt,
  right=6pt,
  top=6pt,
  bottom=6pt,
  title=#1,
  fonttitle=\bfseries,
  before upper={\setlength{\parindent}{0pt}}
}

\newif\ifshowrevision
\definecolor{revisioncolor}{RGB}{0,0,255}

\newcommand{\rev}[1]{%
  \begingroup
  \ifshowrevision
    \color{revisioncolor}%
  \fi
  #1%
  \endgroup
}

\newcommand{\method}{\texttt{GCL-MAD}}

\title{\texttt{GCL-MAD}: Graph-Guided Conflict Localization for LLM Multi-Agent Debate}

\author{
\textbf{
Qiqi Wan$^{1}$,
Jingyun Zhang$^{1,}$\thanks{Corresponding authors.}\hspace{0.4em},
Hao Peng$^{1,*}$,
Li Sun$^{2,*}$,
Zhenhao Huang$^{3}$
} \\[2pt]
\textbf{
Na Han$^{4,*}$,
Cunli Mao$^{5,*}$,
Min He$^{6,*}$,
Hui Lin$^{7,*}$
} \\[8pt]
\normalfont
$^{1}$Beihang University,
$^{2}$Beijing University of Posts and Telecommunications \\
$^{3}$North China Electric Power University,
$^{4}$People's Public Security University of China \\
$^{5}$Kunming University of Science and Technology \\
$^{6}$National Computer Network Emergency Response Technical Team/Coordination Center of China \\
$^{7}$China Academic of Electronics and Information Technology
}

\iclrfinalcopy 

\begin{document}

\maketitle

\begin{abstract}
Multi-agent debate (MAD) has emerged as a promising paradigm for improving the reasoning capabilities of large language models. 
However, final decisions in existing MAD may be influenced by arguments presented with greater fluency or confidence rather than the actual correctness of reasoning.
Moreover, intermediate reasoning errors are often embedded within plausible complete reasoning trajectories, making it difficult to identify which specific steps are responsible for an incorrect conclusion. 
To address these limitations, we propose \method{}, a structured multi-agent debate framework that shifts debate from exchanging complete reasoning trajectories to reasoning about verifiable epistemic components.
Specifically, outputs from agents with complementary roles are organized into structured fields, such as an answer, assumptions, or skeptical points or boundary conditions, with each populated field represented as one epistemic component node.
Based on these components, a graph-construction agent organizes potential relationships among these components into an Epistemic Conflict Graph, where conflict edges are associated with explicit rationales describing their underlying causes. 
Guided by this graph, \method{} identifies conflict-related edges and their associated components, enabling targeted verification only within these regions rather than re-verifying complete reasoning trajectories.
Experiments across six reasoning benchmarks and two backbone models show that \method{} consistently improves reasoning performance and supports more reliable answer correction through localized verification.
\end{abstract}

\section{Introduction}


Large language models (LLMs) have achieved remarkable progress in complex reasoning tasks~\citep{gpt3/nips/Brown20,gpt4/corr/OpenAI23,PaLM/jmlr/Chowdhery23}.
To improve reasoning reliability beyond a single model, recent research has explored collaborative reasoning paradigms that leverage interactions among multiple agents~\citep{AgentVerse/iclr/Chen24,HypoMinds/iclr/Cross25,moa/iclr/Wang25}.
Motivated by human group debate and iterative critique, multi-agent debate (MAD) has emerged as a promising framework for enhancing LLM reasoning.
In existing MAD frameworks, agents independently produce reasoning trajectories, iteratively revise each other's responses, and conclude with aggregation (e.g., voting or consensus-based selection) to produce the final answer~\citep{mad/icml24/du,shouldmad/icml24/Smit}.
By enabling multiple reasoning perspectives to interact, MAD has demonstrated promising improvements in a variety of challenging tasks.

Existing MAD research has explored various strategies to improve the effectiveness and efficiency of multi-agent collaboration.
Some research has investigated debate protocols and aggregation strategies, where agents iteratively exchange responses, critique each other, and then derive final decisions through mechanisms such as majority voting or consensus-based selection~\citep{mad/icml24/du,shouldmad/icml24/Smit,chateval/iclr24/chan,mmad/acl25/feng}.
Another line of work has focused on reducing the cost and improving the stability of debate processes.
For example, sparse communication strategies reduce unnecessary message exchanges~\citep{improvingsparse/emnlp24/li}, while adaptive debate mechanisms identify stable stopping points or improve convergence behaviors during multi-round interactions~\citep{madasd/nips26/hu,encouraging/emnlp24/liang,equilibrium/icml25/yi}.
More recent studies further explored dynamic agent coordination and role specialization to improve the diversity and effectiveness of reasoning interactions~\citep{imad/aaai26/fan,ACE/aaai26/gu}.
These studies demonstrated that improving collaborative reasoning among multiple agents consistently enhances reasoning capabilities.
Despite their different objectives, these approaches mainly refine agent interaction and decision-making, while intermediate correctness is left implicit in the final trajectory.

During debate, agents mainly exchange and revise natural language arguments. 
As a result, the final decision can be influenced by the coherence or confidence of an argument, rather than solely by the correctness of the underlying reasoning. 
If incorrect reasoning is incorporated into subsequent interactions, errors may propagate across agents.
Furthermore, reasoning failures are difficult to attribute to their actual sources because intermediate reasoning elements are entangled within full trajectories.
A wrong conclusion may result from an invalid assumption, an incorrect intermediate step, or a missed constraint, yet these factors are often mixed together in the same reasoning trace.
Without identifying the specific source of failure, MAD systems cannot perform targeted verification and reliable correction.
These limitations suggest that improving MAD reliability requires moving beyond trajectory-level interaction toward a more structured and verifiable representation of reasoning.
What is important is no longer how agents debate, but what they should verify, which remains largely overlooked in existing MAD frameworks.

\begin{figure}[t]
    \centering
    \includegraphics[width=0.9\linewidth]{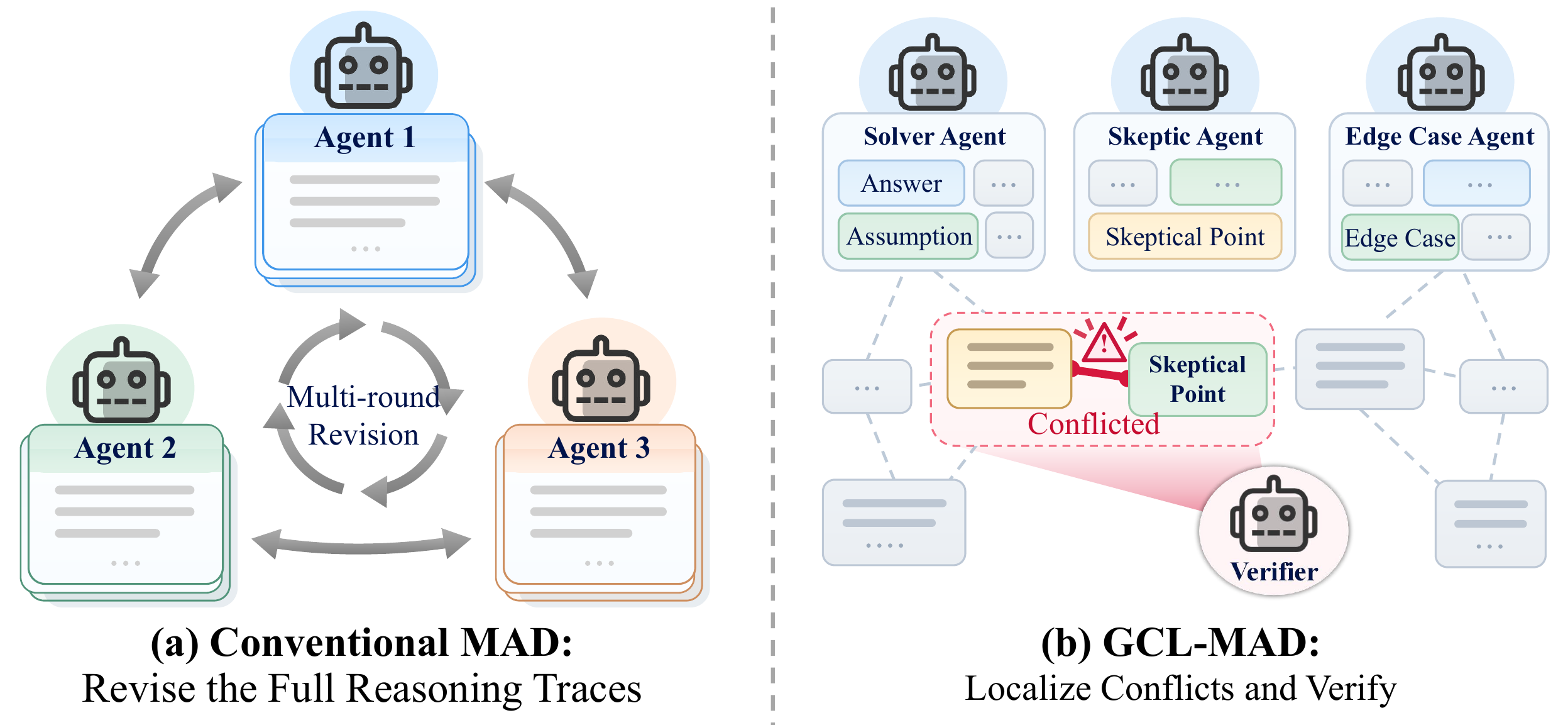}
    \caption{
Comparison between conventional multi-agent debate and the proposed \method{} framework.
}
    \label{fig:comparison}
    \vspace{-2em}
\end{figure}

We propose \method{}, a structured multi-agent debate framework that changes the unit of debate from complete reasoning trajectories to verifiable epistemic components.
As illustrated in Fig.~\ref{fig:comparison}, conventional MAD exchanges and revises complete reasoning traces round by round, whereas \method{} localizes epistemic conflicts on a graph and verifies only conflicted components.
First, complementary agents generate structured reasoning signals from distinct perspectives.
These signals are normalized into epistemic component nodes, each representing one populated output field, such as an answer or a collection of assumptions, reasoning steps, skeptical points, or boundary conditions.
Then, a graph-construction agent organizes these nodes into an Epistemic Conflict Graph.
The graph contains explicit rationales explaining why particular components may be conflicting.
High-confidence conflict-related edges are retained to identify the reasoning components that require further examination.
Finally, \method{} performs targeted verification only on the retained conflict-related edges and their associated epistemic components.
An adjudicator agent integrates the original answer, localized conflict evidence, and verification outcomes to determine whether the answer should be revised.
This design transforms multi-agent debate from unrestricted trajectory exchange to component-level conflict localization, verification, and evidence-grounded adjudication.
In summary, our main contributions are as follows:
\begin{itemize}
    \item We propose \method{}, a structured multi-agent debate framework that shifts the unit of debate from complete reasoning trajectories to epistemic components and models conflicts among these components using an explicit graph representation.
    \item We introduce a conflict-driven reasoning mechanism that constructs epistemic conflict graphs and performs selective verification to identify and correct reasoning errors.
    \item We conduct extensive experiments on six reasoning benchmarks, demonstrating that \method{} achieves competitive accuracy across six reasoning benchmarks, particularly on problems involving implicit assumptions and hidden constraints.
\end{itemize}

\section{Methodology}

\begin{figure}[ht]
    \centering
    \includegraphics[width=\linewidth]{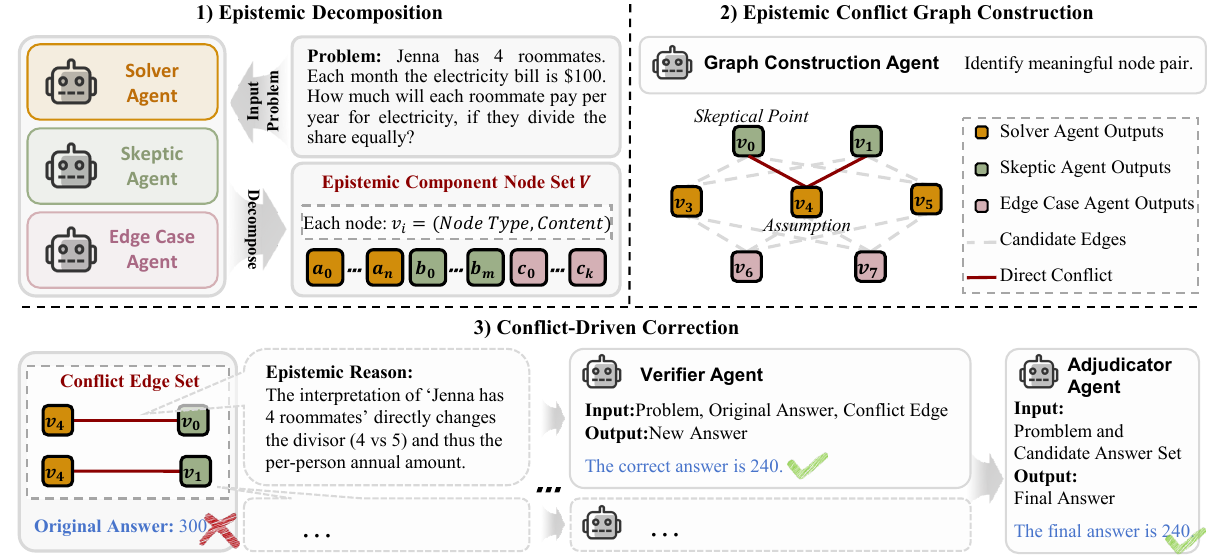}
    \caption{Overview of the proposed \method{} framework. 
}
    \label{fig:framework}
    \vspace{-10pt}
\end{figure}

To improve the reasoning capability of MAD frameworks, we present the \method{} framework.
Given an input problem $x$, \method{} first elicits complementary structured outputs from multiple role-specialized agents and normalizes their populated fields into epistemic component nodes.
It then constructs an Epistemic Conflict Graph to identify conflict-related relationships and their underlying rationales.
Finally, only the retained conflict-related edges and their associated components are verified, and an adjudicator revises the original answer only when the verification outcomes provide sufficient support for an alternative answer.
In \method{}, debate is therefore implemented through structured contention and verification among epistemic components, rather than through the unrestricted exchange of complete reasoning trajectories.
Figure~\ref{fig:framework} illustrates the overall framework.

\subsection{Role-Guided Epistemic Decomposition}

Existing multi-agent reasoning frameworks commonly represent collaboration at the agent level, where nodes correspond to agents and edges specify communication or message-passing patterns~\citep{GPTSwarm/icml/Zhuge24, improvingsparse/emnlp24/li, G-Designer/icml/Zhang25, Graph-of-Agents/iclr26/yun, OFA-MAS/www/Li26, S-DAG/aaai/Dong26}.
Although such formulations enable flexible interaction topologies, the exchanged information is still typically represented by complete or free-form reasoning trajectories.
Consequently, assumptions, intermediate steps, skeptical points, and boundary conditions remain entangled within lengthy textual outputs, making these components difficult to inspect, compare, and verify independently.

To obtain a component-level representation at the granularity of structured output fields, we introduce role-guided epistemic decomposition.
Given an input problem $x$, multiple reasoning perspectives generate complementary structured outputs:
\begin{equation}
    \mathcal{O}=\mathcal{F}_{\mathrm{role}}(x),
\end{equation}
where $\mathcal{O}$ denotes the set of structured outputs produced by reasoning role agents.
Each agent focuses on exposing epistemic information associated with a particular reasoning function, rather than producing a complete, indivisible reasoning trajectory.
These outputs contain both candidate answers and supporting epistemic information, which are further normalized into typed epistemic component nodes:
\begin{equation}
    V=\mathcal{F}_{\mathrm{norm}}(\mathcal{O})=\{v_i\}_{i=1}^{N},
\end{equation}
where $N$ denotes the number of epistemic nodes extracted from the role-guided outputs.
Each epistemic node is represented as $v_i=(t_i,s_i)$,
where $t_i\in\mathcal{T}$ denotes the epistemic type,
$s_i$ is the natural-language content of the component.
The type set $\mathcal{T}$ includes answer, reasoning-step, assumption, uncertainty, and boundary-condition nodes.
This decomposition transforms heterogeneous agent outputs into a unified representation with one node per populated field.
Conflict localization therefore selects pairs of fields for verification, allowing the verifier to inspect the assumptions, reasoning steps, skeptical points, or boundary conditions contained in those fields.
The resulting node set $V$ provides the representational basis for constructing explicit epistemic relations during the subsequent conflict-graph construction stage.

In our implementation, we instantiate three complementary reasoning roles to encourage diverse reasoning perspectives, including a Solver Agent, a Skeptical Agent, and an Edge-case Agent, to expose diverse epistemic signals from solution generation, reasoning critique, and boundary analysis.
The Solver Agent produces the initial answer together with supporting assumptions and reasoning steps, the Skeptical Agent identifies potentially invalid skeptical points and verification targets, and the Edge-case Agent explores boundary conditions and alternative interpretations.
Their outputs are mapped into the common epistemic node space defined above.

\subsection{Epistemic Conflict Graph Construction}
To enable targeted verification, conflicts among epistemic components need to be explicitly represented rather than implicitly inferred from complete reasoning trajectories.
Given the epistemic node set $V$, we construct an Epistemic Conflict Graph by identifying conflict relations among reasoning components.

Rather than considering all possible node pairs, we first select a set of type-compatible candidate component pairs $P_{\mathrm{cand}}=\mathcal{C}(V)\subseteq V\times V$.
For each candidate pair $(v_i,v_j)\in P_{\mathrm{cand}}$, a graph-construction agent determines whether an epistemic conflict exists between the two components.
For identified conflicts, the agent generates a candidate conflict edge set
\begin{equation}
E_{\mathrm{cand}}
=
\left\{
e_k=(v_i,v_j,r_k,m_k,w_k)
\mid
k=1,\dots,M
\right\},
\end{equation}
where $M$ denotes the number of candidate conflict edges.
Here, $r_k\in\mathcal{R_\mathrm{conf}}$ denotes the conflict-oriented edge type,
$m_k$ is a natural-language rationale explaining why the two components may require further examination,
and $w_k$ represents the confidence score of the identified relation.
Then, candidate edges are filtered according to their confidence scores, retaining high-confidence edges to form the final edge set $E$, as detailed in Appendix~\ref{app:conflict-localization}.
The resulting graph is defined as $G=(V,E)$.

The resulting graph contains only high-confidence conflict-oriented relations, which are used to identify epistemic components requiring further examination.
Therefore, the Epistemic Conflict Graph serves as a structured verification routing mechanism, explicitly indicating where conflicts occur and avoiding re-evaluation of complete reasoning trajectory.

\subsection{Conflict-Triggered Verification and Adjudication}
Once the Epistemic Conflict Graph is constructed, \method{} verifies only the retained conflict-related edges and their associated epistemic components.
Based on the identified conflict edges, \method{} performs edge-level verification to distinguish actual reasoning errors from harmless disagreements.
The resulting verification evidence is then aggregated for final adjudication, where answer revisions are made only when supported by explicit evidence.

\subsubsection{Edge-Level Conflict Verification.}

For each conflict-related edge $e_k\in E$, a verifier agent receives the original problem $x$, the initial answer $a_0$, a node subset $V_k\subseteq V$, and the conflict edge $e_k$ with its rationale.
The subset $V_k$ contains the two endpoint nodes of $e_k$ and the baseline answer node $a_0$ when present.
Each included node retains its complete field content; if a reasoning-step node is an endpoint, the verifier receives all steps in that field.
It then evaluates whether the identified conflict invalidates the original answer:
\begin{equation}
(\tilde a_k,\rho_k)
=
\mathcal{F}_{\mathrm{ver}}
(x,a_0,V_k,e_k),
\end{equation}
where $\tilde a_k$ denotes the answer supported by the verification result and $\rho_k$ denotes the associated verification rationale.

If the conflict does not invalidate the original reasoning, the verifier retains the original answer.
Otherwise, it proposes an alternative answer supported by localized verification evidence.
The verification results that produce alternative answers are collected as\footnote{Answer comparison and candidate deduplication use dataset-specific normalized values. Mathematical equivalence is not checked before adjudication; equivalent MATH expressions may therefore remain distinct. See Appendix~\ref{app:answer-format} for normalization and scoring details.}
\begin{equation}
\mathcal{Z}
=
\{(e_k,\tilde a_k,\rho_k)\mid e_k\in E,\tilde a_k\neq a_0\}.
\end{equation}
The candidate-answer set is constructed by
\begin{equation}
\mathcal{A}
=
\{a_0\}
\cup
\{\tilde a_k\mid(e_k,\tilde a_k,\rho_k)\in\mathcal{Z}\}.
\end{equation}

\subsubsection{Verification-Grounded Adjudication.}

Instead of relying on majority voting, \method{} performs evidence-grounded adjudication.
If all verification results support the original answer, \method{} directly returns original answer.
Otherwise, a dedicated adjudicator receives the original answer, the candidate answers, and their corresponding verification evidence, and selects the final answer based on the provided evidence.
Formally, 
\begin{equation}
    y^{*}=\mathcal{F}_{\mathrm{judge}}(x,\mathcal{A},\mathcal{Z}).
\end{equation}
To avoid unnecessary revisions, the adjudicator follows a conservative decision strategy: the original answer is retained by default and replaced only when the verification evidence provides stronger support for an alternative answer.
Consequently, answer correction is driven by explicit epistemic evidence rather than answer frequency or persuasive dialogue. 

Appendix~\ref{app:conflict-localization} presents the details of the Epistemic Conflict Graph constructed.
Algorithm~\ref{alg} in appendix~\ref{sec:alg} presents an overview of \method{}.

\section{Experiments}
We report experiments on six reasoning benchmarks with two backbone LLMs.
Our experiments include (1) comparisons with existing reasoning baselines, (2) ablation studies on key components, (3) answer transition analysis to evaluate correction reliability, and (4) judge intervention analysis to examine selective verification behavior.
All prompts used in this work are provided in Appendix~\ref{app:agent-prompts}.

\subsection{Experimental Setup}
\label{sec:expsetup}

\subsubsection{Datasets.}
We conduct experiments on six representative reasoning benchmarks. GSM8K~\citep{GSM8K/corr/Cobbe21} and MATH~\citep{math/nips/Hendrycks21} evaluate mathematical reasoning. CommonsenseQA (CSQA)~\citep{CommonsenseQA/naacl/TalmorHLB19} and ARC-Challenge (ARC-C)~\citep{arcc/corr/Clark18} assess commonsense and scientific reasoning abilities, respectively. MMLU-Pro(MMLU-P)~\citep{mmlupro/nips/Wang24} and GPQA~\citep{gpqa/corr/Rein23} further evaluate knowledge-intensive reasoning across a wide range of domains. 
More details on dataset setups are provided in Appendix~B.1.
                        
\subsubsection{Baselines.}

We compare our method against two categories of agentic reasoning baselines.
(1) \textbf{Single-agent reasoning methods}, including Vanilla prompting, Chain-of-Thought (CoT)~\citep{cot/nips22/wei}, Self-Consistency (SC)~\citep{sc/iclr23/Wang}, CompLexCoT~\citep{complexcot/iclr23/Zhou}, and Self-Refine (SR)~\citep{sr/nips23/Madaan}.
(2) \textbf{Multi-agent debate methods}, including Multi-Agent Debate (MAD)~\citep{mad/icml24/du}, MAD with Adaptive Stability Detection (MAD-ASD)~\citep{madasd/nips26/hu}, ECON~\citep{equilibrium/icml25/yi}, iMAD~\citep{imad/aaai26/fan}, and MADC~\citep{madc/aaai/Zhang26}. 
These approaches improve reasoning through interactions among multiple agents.
More details on baseline setups are provided in Appendix~\ref{sec:Implementation_Details}.

\subsubsection{Implementation Details.}
We leverage \textit{GPT-5-mini}~\citep{singh2025openaigpt-5} and \textit{DeepSeek-V4-Flash}~\citep{xu2026deepseek-v4} as backbone language models for all experiments.
All models are accessed through their respective APIs. Unless otherwise specified, the conflict-edge retention threshold is fixed at $\tau=3$ for all experiments. 
For fair comparison, we use the same generation configuration across methods within each backbone, with a maximum output length of 4096 tokens.\footnote{GPT-5-mini uses its supported/default temperature setting of 1.0. DeepSeek-V4-Flash is run in thinking mode with the default reasoning effort set to \texttt{high}; although \texttt{temperature=1.0} is supplied, it does not affect generation in this mode.}
Each experiment is repeated three times using three fixed random seeds, with each seed defining a different sampled data subset.
Unless otherwise specified, all baselines are implemented under the same experimental settings.

\subsection{Main Results}

\begin{table}[t]
\caption{
Accuracy (\%) on six reasoning benchmarks with GPT-5-mini and DeepSeek-V4-Flash.
Results are reported as mean $\pm$ standard deviation over three independent runs.
The best mean result in each column is shown in \textbf{bold}, and the second-best mean result is \underline{underlined}.
}
\centering
\resizebox{\textwidth}{!}{
\begin{tabular}{l
cccccc
cccccc}
\toprule
& \multicolumn{6}{c}{GPT-5-mini}
& \multicolumn{6}{c}{DeepSeek-V4-Flash} \\
\cmidrule(lr){2-7} \cmidrule(lr){8-13}

\textbf{Method}
& {\fontsize{6.5pt}{7.5pt}\selectfont\textbf{GSM8K}}
& {\fontsize{6.5pt}{7.5pt}\selectfont\textbf{MATH}}
& {\fontsize{6.5pt}{7.5pt}\selectfont\textbf{CSQA}}
& {\fontsize{6.5pt}{7.5pt}\selectfont\textbf{ARC-C}}
& {\fontsize{6.5pt}{7.5pt}\selectfont\textbf{MMLU-P}}
& {\fontsize{6.5pt}{7.5pt}\selectfont\textbf{GPQA}}
& {\fontsize{6.5pt}{7.5pt}\selectfont\textbf{GSM8K}}
& {\fontsize{6.5pt}{7.5pt}\selectfont\textbf{MATH}}
& {\fontsize{6.5pt}{7.5pt}\selectfont\textbf{CSQA}}
& {\fontsize{6.5pt}{7.5pt}\selectfont\textbf{ARC-C}}
& {\fontsize{6.5pt}{7.5pt}\selectfont\textbf{MMLU-P}}
& {\fontsize{6.5pt}{7.5pt}\selectfont\textbf{GPQA}} \\
\midrule

\multicolumn{13}{c}{\textit{Single Agent}} \\
\midrule

Vanilla
& 84.11{\scriptsize $\pm$1.07}
& 78.00{\scriptsize $\pm$1.53}
& 84.67{\scriptsize $\pm$1.15}
& 96.09{\scriptsize $\pm$0.84}
& 73.33{\scriptsize $\pm$0.58}
& 68.30{\scriptsize $\pm$0.22}
& 93.56{\scriptsize $\pm$1.17}
& 76.67{\scriptsize $\pm$0.88}
& 82.44{\scriptsize $\pm$1.50}
& 95.53{\scriptsize $\pm$0.84}
& 73.78{\scriptsize $\pm$1.39}
& 46.28{\scriptsize $\pm$0.46} \\

CoT
& 86.11{\scriptsize $\pm$0.77}
& 83.67{\scriptsize $\pm$1.33}
& 87.67{\scriptsize $\pm$1.00}
& 95.86{\scriptsize $\pm$1.08}
& 79.33{\scriptsize $\pm$0.88}
& 67.49{\scriptsize $\pm$0.34}
& 93.22{\scriptsize $\pm$0.96}
& 75.22{\scriptsize $\pm$1.26}
& 84.67{\scriptsize $\pm$1.15}
& 95.97{\scriptsize $\pm$1.16}
& 75.56{\scriptsize $\pm$1.39}
& 45.01{\scriptsize $\pm$0.93} \\

SC
& 91.56{\scriptsize $\pm$1.07}
& 85.33{\scriptsize $\pm$1.00}
& 87.44{\scriptsize $\pm$0.84}
& 95.97{\scriptsize $\pm$0.89}
& 77.78{\scriptsize $\pm$1.07}
& 72.77{\scriptsize $\pm$0.80}
& 95.22{\scriptsize $\pm$0.19}
& 79.44{\scriptsize $\pm$0.69}
& \textbf{87.44}{\scriptsize $\pm$0.84}
& 94.85{\scriptsize $\pm$0.84}
& 78.89{\scriptsize $\pm$0.77}
& 59.75{\scriptsize $\pm$0.46} \\

CompLexCoT
& 88.56{\scriptsize $\pm$0.38}
& 86.33{\scriptsize $\pm$1.20}
& 87.22{\scriptsize $\pm$1.39}
& 97.87{\scriptsize $\pm$0.84}
& \underline{79.56}{\scriptsize $\pm$0.51}
& 72.62{\scriptsize $\pm$0.56}
& 95.22{\scriptsize $\pm$1.39}
& 79.44{\scriptsize $\pm$0.77}
& 83.78{\scriptsize $\pm$1.35}
& 96.20{\scriptsize $\pm$1.69}
& 79.89{\scriptsize $\pm$0.19}
& 58.63{\scriptsize $\pm$0.72} \\

SR
& 86.44{\scriptsize $\pm$1.02}
& 84.00{\scriptsize $\pm$0.58}
& 88.00{\scriptsize $\pm$1.00}
& \underline{98.43}{\scriptsize $\pm$0.84}
& 78.67{\scriptsize $\pm$1.53}
& 71.65{\scriptsize $\pm$0.67}
& \underline{96.11}{\scriptsize $\pm$1.84}
& 77.78{\scriptsize $\pm$1.07}
& 86.11{\scriptsize $\pm$1.02}
& 96.31{\scriptsize $\pm$1.54}
& 79.33{\scriptsize $\pm$1.00}
& 52.38{\scriptsize $\pm$0.78} \\

\midrule
\multicolumn{13}{c}{\textit{Multi-Agent Debate}} \\
\midrule

MAD$_{T=3}$
& 88.00{\scriptsize $\pm$0.88}
& 86.00{\scriptsize $\pm$1.67}
& 86.67{\scriptsize $\pm$0.88}
& 96.98{\scriptsize $\pm$1.54}
& 78.78{\scriptsize $\pm$1.39}
& \underline{73.96}{\scriptsize $\pm$0.90}
& 94.44{\scriptsize $\pm$0.84}
& \underline{81.11}{\scriptsize $\pm$1.84}
& 84.44{\scriptsize $\pm$0.51}
& \textbf{96.76}{\scriptsize $\pm$0.77}
& 78.33{\scriptsize $\pm$0.67}
& \underline{60.42}{\scriptsize $\pm$0.34} \\

ECON
& 87.33{\scriptsize $\pm$0.67}
& 78.44{\scriptsize $\pm$0.69}
& 88.11{\scriptsize $\pm$0.19}
& 94.07{\scriptsize $\pm$1.03}
& 78.11{\scriptsize $\pm$1.17}
& 72.47{\scriptsize $\pm$0.34}
& 95.56{\scriptsize $\pm$0.19}
& 76.67{\scriptsize $\pm$0.88}
& 84.33{\scriptsize $\pm$1.15}
& 94.74{\scriptsize $\pm$0.77}
& 76.67{\scriptsize $\pm$1.15}
& 59.00{\scriptsize $\pm$0.72} \\

MAD-ASD
& 91.67{\scriptsize $\pm$1.15}
& \underline{87.89}{\scriptsize $\pm$0.19}
& \textbf{89.22}{\scriptsize $\pm$0.69}
& 96.87{\scriptsize $\pm$1.03}
& 77.78{\scriptsize $\pm$1.39}
& 60.42{\scriptsize $\pm$0.56}
& 93.56{\scriptsize $\pm$0.69}
& 80.33{\scriptsize $\pm$0.58}
& 83.56{\scriptsize $\pm$0.69}
& 95.53{\scriptsize $\pm$1.08}
& 70.00{\scriptsize $\pm$1.15}
& 31.40{\scriptsize $\pm$0.72} \\

iMAD
& 92.89{\scriptsize $\pm$1.39}
& 85.56{\scriptsize $\pm$1.02}
& 85.78{\scriptsize $\pm$1.07}
& 95.97{\scriptsize $\pm$0.89}
& 79.22{\scriptsize $\pm$1.39}
& 65.62{\scriptsize $\pm$0.39}
& 94.22{\scriptsize $\pm$0.38}
& 78.33{\scriptsize $\pm$2.00}
& \underline{86.44}{\scriptsize $\pm$1.39}
& \underline{96.64}{\scriptsize $\pm$1.21}
& \underline{80.56}{\scriptsize $\pm$0.69}
& 57.51{\scriptsize $\pm$0.26} \\

MADC
& \underline{94.11}{\scriptsize $\pm$0.77}
& 87.67{\scriptsize $\pm$0.33}
& \underline{88.44}{\scriptsize $\pm$1.07}
& 97.87{\scriptsize $\pm$1.27}
& 77.89{\scriptsize $\pm$1.07}
& 61.24{\scriptsize $\pm$0.68}
& 92.22{\scriptsize $\pm$0.51}
& 70.78{\scriptsize $\pm$0.38}
& 82.33{\scriptsize $\pm$1.53}
& 94.07{\scriptsize $\pm$1.08}
& 61.89{\scriptsize $\pm$0.96}
& 31.99{\scriptsize $\pm$0.26} \\

\textbf{\method{} (Ours)}
& \textbf{96.56}{\scriptsize $\pm$0.19}
& \textbf{88.89}{\scriptsize $\pm$1.02}
& 88.11{\scriptsize $\pm$0.96}
& \textbf{98.55}{\scriptsize $\pm$1.03}
& \textbf{79.78}{\scriptsize $\pm$0.69}
& \textbf{74.78}{\scriptsize $\pm$0.77}
& \textbf{96.56}{\scriptsize $\pm$0.51}
& \textbf{83.89}{\scriptsize $\pm$1.68}
& 85.89{\scriptsize $\pm$1.17}
& \underline{96.64}{\scriptsize $\pm$1.16}
& \textbf{80.67}{\scriptsize $\pm$1.15}
& \textbf{61.24}{\scriptsize $\pm$0.46} \\

\bottomrule
\end{tabular}
}
\label{tab:main_results}
\end{table}

We evaluate \method{} on six reasoning benchmarks using GPT-5-mini and DeepSeek-V4-Flash, and compare it with both single-agent reasoning methods and multi-agent debate baselines.
As shown in Table~\ref{tab:main_results}, \method{} demonstrates competitive performance across the evaluated benchmarks and backbone models.
The results support the effectiveness of component-level conflict localization for improving the reliability of multi-agent reasoning.
The gains are more pronounced on more challenging reasoning benchmarks, including MATH, MMLU-P, and GPQA, where \method{} achieves strong improvements across the evaluated backbone models.
By organizing agent outputs into fields and verifying the contents of fields connected by retained conflict edges, \method{} can identify and correct reasoning failures while reducing the risk of unnecessary modifications to already reliable predictions.

Compared with conventional MAD variants, \method{} shows competitive and relatively stable performance across datasets and backbone models.
Some existing methods exhibit substantial performance variations when the backbone model or task changes.
In contrast, \method{} reduces unnecessary revisions and improves the reliability of final decisions.
However, \method{} does not consistently dominate on all datasets.
On CSQA and ARC-C, the relative gains are more limited compared with tasks involving deeper reasoning.
This is because these benchmarks often emphasize commonsense knowledge recognition or short-form reasoning, where aggregating multiple reasoning perspectives may already provide sufficient information.
For such tasks, methods such as Self-Refine may already improve responses through iterative self-feedback.
The comparison across backbone models further reveals that MAD performance depends not only on the debate mechanism itself but also on the underlying reasoning capability of the base model.
Overall, GPT-5-mini achieves stronger results than DeepSeek-V4-Flash across most benchmarks, suggesting that multi-agent frameworks can amplify existing reasoning abilities but cannot fully compensate for limitations of the backbone model.
Nevertheless, \method{} remains competitive across both backbone models, indicating that its benefit comes from the proposed reasoning structure rather than model-specific characteristics.

\subsection{Ablation Study}

\begin{figure}[ht]
    \centering
    \includegraphics[width=0.8\linewidth]{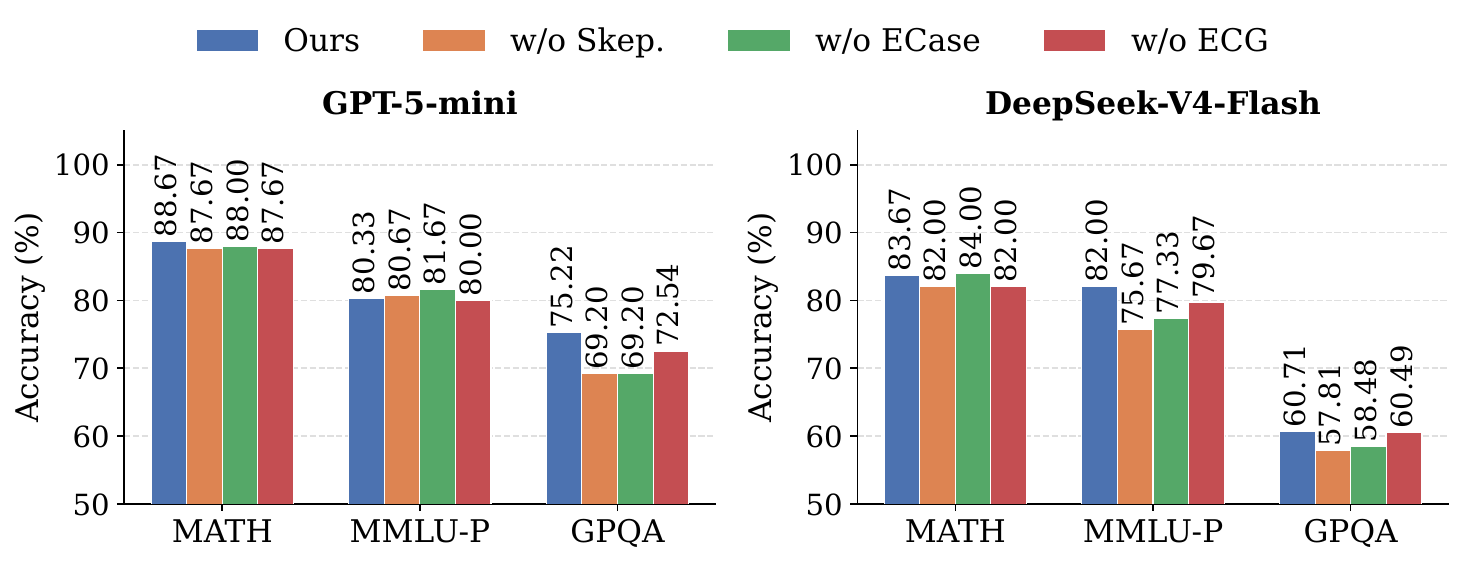}
    \caption{Ablation results of \method{} on MATH, MMLU-P, and GPQA using GPT-5-mini and DeepSeek-V4-Flash.}
    \label{fig:ablation}
    \vspace{-10pt}
\end{figure}

We conduct ablation studies on MATH, MMLU-P, and GPQA to evaluate the contribution of the main components in \method{} as shown in Figure~\ref{fig:ablation}.
We use w/o Skep., w/o ECase, and w/o ECG to denote variants without the Skeptic Agent, Edge-case Agent, and Epistemic Conflict Graph, respectively.
In w/o ECG, all three role agents still produce their structured outputs, but graph construction and conflict-guided verification are removed.
The adjudicator directly receives the original problem and the structured outputs from the role agents without localized conflict evidence.
This variant therefore evaluates the contribution of the ECG-guided verification pathway.

The variants generally underperform the full method, indicating that the role agents and the graph-guided verification pathway contribute to its observed performance.
The effect of the Skeptic Agent is particularly evident on GPQA, where removing skeptical analysis causes a performance drop for both backbone models.
This indicates that explicitly challenging assumptions and identifying potentially unreliable reasoning elements is important for knowledge-intensive reasoning tasks, where errors often originate from hidden premises rather than surface-level derivations.
The Edge-case Agent provides additional benefits by exploring boundary conditions.
Although removing this module does not consistently reduce performance on every benchmark, the full model achieves more stable results across tasks.
Removing the ECG-guided verification pathway decreases performance across most evaluated settings, suggesting that diverse reasoning signals alone are insufficient without explicit conflict localization and targeted verification.

\subsection{Answer Transition Analysis} \label{sec:Transition}

\begin{table}[ht]
\caption{
Answer transition analysis on MATH and GPQA. 
Transitions are measured from each method's initial single-agent prediction to its final output after debate or verification.
$\times\!\to\!\checkmark$ denotes cases corrected from wrong to correct, while 
$\checkmark\!\to\!\times$ denotes cases changed from correct to wrong.
$\Delta$ACC denotes the net accuracy change, calculated as 
$\times\!\to\!\checkmark-\checkmark\!\to\!\times$.
All transition values and $\Delta$ACC are reported as percentages (\%).
}
\centering
\footnotesize
\resizebox{\textwidth}{!}{
\begin{tabular}{lccc ccc ccc ccc}
\toprule
& \multicolumn{6}{c}{GPT-5-mini}
& \multicolumn{6}{c}{DeepSeek-V4-Flash} \\
\cmidrule(lr){2-7} \cmidrule(lr){8-13}

& \multicolumn{3}{c}{\textbf{MATH}}
& \multicolumn{3}{c}{\textbf{GPQA}}
& \multicolumn{3}{c}{\textbf{MATH}}
& \multicolumn{3}{c}{\textbf{GPQA}} \\
\cmidrule(lr){2-4} \cmidrule(lr){5-7}
\cmidrule(lr){8-10} \cmidrule(lr){11-13}

\textbf{Method}
& $\times\!\to\!\checkmark$ & $\checkmark\!\to\!\times$ & \textbf{$\Delta$ACC}
& $\times\!\to\!\checkmark$ & $\checkmark\!\to\!\times$ & \textbf{$\Delta$ACC}
& $\times\!\to\!\checkmark$ & $\checkmark\!\to\!\times$ & \textbf{$\Delta$ACC}
& $\times\!\to\!\checkmark$ & $\checkmark\!\to\!\times$ & \textbf{$\Delta$ACC} \\
\midrule

MAD$_{T=3}$
& 0.33 & 1.00 & $\downarrow0.67$
& 5.13 & 0.45 & $\uparrow4.68$
& 2.67 & 0.60 & $\uparrow2.07$
& 9.60 & 0.00 & $\uparrow9.60$ \\

MAD-ASD
& 0.33 & 0.33 & $0.00$
& 0.89 & 0.45 & $\uparrow0.44$
& 0.33 & 0.00 & $\uparrow0.33$
& 0.00 & 0.00 & $0.00$ \\

MADC
& 0.33 & 0.00 & $\uparrow0.33$
& 1.12 & 1.56 & $\downarrow0.44$
& 0.00 & 0.00 & $0.00$
& 0.45 & 3.79 & $\downarrow3.34$ \\

\textbf{\method{}}
& 1.33 & 0.60 & $\uparrow0.73$
& 5.80 & 0.00 & $\uparrow5.80$
& 2.67 & 0.00 & $\uparrow2.67$
& 3.57 & 0.23 & $\uparrow3.34$ \\

\bottomrule
\end{tabular}
}
\label{tab:transition}
\vspace{-1em}
\end{table}

We further analyze how different debate methods modify model predictions before and after interaction.
Table~\ref{tab:transition} reports answer transitions on MATH and GPQA.
$\times\!\to\!\checkmark$ denotes cases where an initially incorrect answer is corrected. $\checkmark\!\to\!\times$ denotes cases where an initially correct answer is changed to an incorrect one.
The results support the effectiveness of component-level conflict localization in achieving more reliable reasoning correction.

Across different benchmarks and backbone models, \method{} consistently produces positive accuracy gains while maintaining relatively low rates of incorrect revisions.
The advantage is particularly clear on GPT-5-mini GPQA, where \method{} achieves the largest net accuracy gain without introducing any incorrect revisions.
The comparison with conventional MAD methods further highlights the importance of balancing effective correction with revision reliability.
For example, on DeepSeek-V4-Flash GPQA, MAD$_{T=3}$ achieves a larger wrong-to-right transition rate and a larger net accuracy gain than \method{}, showing that conventional debate can be highly effective in some settings.
However, its performance is less consistent across benchmarks, as it also produces a negative net accuracy change on GPT-5-mini MATH.
The transition analysis demonstrates that \method{} improves multi-agent reasoning by consistently achieving positive accuracy gains while controlling unnecessary revisions across different settings.

\subsection{Controlled Comparison of Verification Routing}
\label{sec:routing_comparison}

\begin{table*}[ht]
\centering
\small
\setlength{\tabcolsep}{3.2pt}
\caption{
Controlled comparison of verification routing strategies on MATH and GPQA
with GPT-5-mini and DeepSeek-V4-Flash as backbone models.
For each example, all baseline variants are assigned the same number of
verifier calls as ECG Routing, except All Compatible Edges, which
exhaustively verifies all compatible candidate edges.
}
\label{tab:routing_comparison}
\resizebox{\textwidth}{!}{%
\begin{tabular}{l|l|cccccccc}
\toprule
& & \multicolumn{4}{c}{MATH} & \multicolumn{4}{c}{GPQA} \\
\cmidrule(lr){3-6} \cmidrule(lr){7-10}
Backbone & Routing Method
& $\mathrm{W}\!\rightarrow\!\mathrm{C}$
& $\mathrm{C}\!\rightarrow\!\mathrm{W}$
& $\Delta$
& Acc.
& $\mathrm{W}\!\rightarrow\!\mathrm{C}$
& $\mathrm{C}\!\rightarrow\!\mathrm{W}$
& $\Delta$
& Acc. \\
\midrule

GPT-5-mini & \textbf{ECG Routing}
& \textbf{1.33} & \textbf{0.67} & \textbf{+0.67} & \textbf{88.67}
& \textbf{5.80} & \textbf{0.00} & \textbf{+5.80} & \textbf{75.22} \\

& Flat Conflict Ranking
& 1.33 & 1.33 & 0.00 & 88.00
& 5.13 & 0.22 & +4.91 & 74.33 \\

& Disagreement-only Routing
& 1.00 & 1.00 & 0.00 & 88.00
& 4.46 & 0.45 & +4.02 & 73.44 \\

& Lexical Routing
& 1.00 & 1.67 & -0.67 & 87.33
& 4.02 & 0.67 & +3.35 & 72.77 \\

& Random Routing
& 0.67 & 1.67 & -1.00 & 87.00
& 3.57 & 0.00 & +3.57 & 72.99 \\

& Full-trajectory Verification
& 1.33 & 2.67 & -1.33 & 86.67
& 4.02 & 2.68 & +1.34 & 70.76 \\

& All Compatible Edges
& 2.00 & 3.67 & -1.67 & 86.33
& 6.25 & 6.70 & -0.45 & 68.97 \\

\midrule

\rev{DeepSeek-V4-Flash} & \rev{\textbf{ECG Routing}}
& \rev{\textbf{2.67}} & \rev{\textbf{0.00}}
& \rev{\textbf{+2.67}} & \rev{\textbf{83.89}}
& \rev{\textbf{3.57}} & \rev{\textbf{0.23}}
& \rev{\textbf{+3.34}} & \rev{\textbf{61.60}} \\

& \rev{Flat Conflict Ranking}
& \rev{0.33} & \rev{0.00}
& \rev{+0.33} & \rev{81.55}
& \rev{2.23} & \rev{0.67}
& \rev{+1.56} & \rev{59.82} \\

& \rev{Disagreement-only Routing}
& \rev{1.33} & \rev{0.33}
& \rev{+1.00} & \rev{82.22}
& \rev{1.79} & \rev{0.89}
& \rev{+0.90} & \rev{59.16} \\

& \rev{Lexical Routing}
& \rev{1.67} & \rev{2.33}
& \rev{-0.66} & \rev{80.56}
& \rev{1.12} & \rev{1.56}
& \rev{-0.44} & \rev{57.82} \\

& \rev{Random Routing}
& \rev{1.00} & \rev{2.33}
& \rev{-1.33} & \rev{79.89}
& \rev{2.01} & \rev{0.45}
& \rev{+1.56} & \rev{59.82} \\

& \rev{Full-trajectory Verification}
& \rev{3.00} & \rev{4.67}
& \rev{-1.67} & \rev{79.55}
& \rev{2.46} & \rev{4.24}
& \rev{-1.78} & \rev{56.48} \\

& \rev{All Compatible Edges}
& \rev{4.33} & \rev{6.67}
& \rev{-2.34} & \rev{78.88}
& \rev{3.79} & \rev{6.03}
& \rev{-2.24} & \rev{56.02} \\

\bottomrule
\end{tabular}%
}
\end{table*}

To isolate the contribution of the proposed Epistemic Conflict Graph (ECG) as a verification-routing mechanism, \rev{we conduct controlled comparisons on MATH and GPQA using GPT-5-mini  and DeepSeek-V4-Flash as backbone models.} All variants reuse the same role-agent outputs and keep the verifier and adjudication procedure unchanged. For each example $i$, let $K_i$ denote the number of conflict edges retained by ECG Routing. All baseline variants use $K_i$ verifier calls for the same example, except \textit{All Compatible Edges}, which exhaustively verifies the entire compatible candidate-edge set. This design controls the amount of verification while varying how verification targets are selected.

We consider five matched-budget alternatives. \textit{Flat Conflict Ranking} retains the conflict-review signal but removes the graph-based merging and structural filtering rules, selecting the top-$K_i$ reviewed conflicts directly. \textit{Disagreement-only Routing} selects verification targets according to textual disagreement between Solver components and skeptical or edge-case components, without explicitly modeling typed epistemic relations. \textit{Lexical Routing} ranks compatible component pairs using lexical similarity and verifies the top-$K_i$ pairs. \textit{Random Routing} uniformly samples $K_i$ compatible edges and serves as a control for whether additional verification alone is sufficient. Finally, \textit{Full-trajectory Verification} uses the same number of verifier calls as ECG, but each call re-examines the complete Solver reasoning trajectory rather than a localized conflict. In addition, \textit{All Compatible Edges} verifies every compatible candidate edge to test whether exhaustive verification is preferable to selective routing.

Table~\ref{tab:routing_comparison} reports the resulting answer transitions. Since all matched-budget methods start from the same Solver predictions, differences in final accuracy can be directly attributed to their net correction behavior. We report the percentage of initially incorrect answers corrected after verification ($\mathrm{W}\!\rightarrow\!\mathrm{C}$), the percentage of initially correct answers changed to incorrect ones ($\mathrm{C}\!\rightarrow\!\mathrm{W}$), and the resulting net accuracy change
$\Delta\mathrm{Acc}=\mathrm{W}\!\rightarrow\!\mathrm{C}-\mathrm{C}\!\rightarrow\!\mathrm{W}$.

\rev{The comparison across both backbones highlights two complementary effects of ECG routing.} First, under the same verification budget, ECG achieves larger net correction gains while introducing fewer or comparable erroneous revisions than alternative routing strategies. \rev{Random and lexical routing yield weaker gains, while disagreement-only routing and flat conflict ranking also trail ECG, supporting the value of structured conflict selection.}

\subsection{Judge Intervention Analysis}
\begin{table}[ht]
\caption{
Judge intervention analysis across six benchmarks using GPT-5-mini and DeepSeek-V4-Flash.
J. Rate denotes the percentage of examples where the judge module is triggered.
I. Acc denotes the accuracy on the intervention subset.
Edges/Q denotes the average number of retained conflict-related edges per example,
averaged over all examples, including examples for which adjudication is not triggered.
}
\centering
\small
\setlength{\tabcolsep}{4.2pt}
\renewcommand{\arraystretch}{1.05}
\begin{tabular}{lccc ccc}
\toprule
& \multicolumn{3}{c}{GPT-5-mini}
& \multicolumn{3}{c}{DeepSeek-V4-Flash} \\
\cmidrule(lr){2-4} \cmidrule(lr){5-7}
\textbf{Dataset}
& \textbf{J. Rate} & \textbf{I. Acc} & \textbf{Edges/Q}
& \textbf{J. Rate} & \textbf{I. Acc} & \textbf{Edges/Q}  \\
\midrule
GSM8K    & 2.3\%  & 0.857 & 2.30 & 6.0\%  & 0.667 & 0.62 \\
MATH     & 4.7\%  & 0.786 & 2.35 & 3.7\%  & 1.000 & 0.14 \\
CSQA     & 12.3\% & 0.649 & 3.67 & 17.3\% & 0.635 & 2.55 \\
ARC-C    & 5.4\%  & 0.875 & 3.15 & 3.4\%  & 0.700 & 1.51 \\
MMLU-P   & 9.0\%  & 0.630 & 2.94 & 4.7\%  & 0.643 & 1.35 \\
GPQA     & 12.9\% & 0.534 & 2.44 & 6.9\%  & 0.600 & 1.04 \\
\bottomrule
\end{tabular}
\label{tab:judge_intervention}
\vspace{-10pt}
\end{table}

We analyze the behavior of the judge module to examine whether \method{} performs verification and adjudication selectively rather than relying on global re-evaluation.
Together with the transition analysis, these results indicate that \method{} improves reasoning reliability through selective conflict identification and evidence-grounded adjudication, rather than increasing unrestricted interaction or repeated answer revision.

As shown in Table~\ref{tab:judge_intervention}, the judge is activated only for a small fraction of examples across different benchmarks and backbone models.
The intervention patterns also vary across tasks, with benchmarks such as GPQA and CSQA triggering adjudication more frequently.
Importantly, J. Rate measures only how often adjudication is triggered and does not directly reflect how often verification is performed, since retained edges may be verified without producing an alternative answer.
Edges/Q is averaged over all examples and reflects the average number of retained conflict-related edges, and thus verifier calls, per example.
Overall, these results show that \method{} performs adjudication selectively while verification is guided by a limited set of localized conflict edges rather than complete reasoning trajectories.

\section{Conclusion}

In this paper, we proposed \method{}, a structured multi-agent debate framework that localizes conflicts between fields of structured agent outputs.
\method{} represents each populated output field as an epistemic component node, constructs an Epistemic Conflict Graph, and selectively verifies conflict edges and the contents of their associated fields.
This design enables correcting reasoning errors caused by hidden assumptions or complex constraints.
Experiments across six reasoning benchmarks and two backbone models show that \method{} achieves competitive reasoning performance across diverse settings while supporting reliable answer correction through localized verification.
Future work will extend component-level conflict localization to more open-ended reasoning tasks.
We envision moving beyond fixed decomposition and verification pipelines toward more autonomous reasoning systems.
Such systems can dynamically discover epistemic structures, adapt reasoning roles, and plan verification trajectories according to the characteristics of different reasoning tasks.

\newpage

\subsection*{AI use statement}

In this work, we used generative AI tools to edit the manuscript to improve readability, including polishing grammar, wording, and clarity. We reviewed all AI-assisted edits and verified that they did not alter the technical content, scientific claims, experimental results, or conclusions of the work. We take responsibility for the final content of this work, including text, claims, or artifacts produced with the aid of generative AI.

\subsection*{Reproducibility Statement}

We provide detailed experimental settings to facilitate reproduction of our results. The experimental setup are described in Section~\ref{sec:expsetup}, with additional details on dataset and baseline configurations provided in Appendix~\ref{sec:Implementation_Details}. 
All experiments are repeated using three fixed random seeds (42, 43, and 44), with each seed defining a different sampled data subset where subsampling is applied.
The code is available at \url{https://github.com/asfhkgrfgd/GCL-MAD}.

\subsubsection*{Acknowledgments}
This work was supported by the Hebei Provincial Science and Technology Program (Grant No. 26280103D), the NSFC Joint Fund Key Project (Grant No. U25B2029), the Beijing Natural Science Foundation (Grant No. L253021), Major Science Technology Special Projects of Yunnan Province (Grants No. 202502AD080012 and 202502AD080006), and the Scientific Research Project of Higher Education Institutions of Hebei Province (Grant No. CYZD2026005).

\bibliography{iclr2027_conference}
\bibliographystyle{iclr2027_conference}

\newpage
\appendix

\section{Related Work}

\subsection{Prompt-Based LLM Reasoning}
Prompt-based methods significantly enhance the complex reasoning capabilities of large language models~\citep{cotsurvey/acl24/Chu}.
Foundational Chain-of-Thought (CoT) methods~\citep{cot/nips22/wei}, together with variants~\citep{zerocot/nips22/Kojima,complexcot/iclr23/Zhou}, demonstrate that step-by-step reasoning improves performance on complex reasoning tasks.
Self-Consistency~\citep{sc/iclr23/Wang} samples multiple reasoning paths and selects the most frequent answer, enhancing robustness and accuracy.
Self-Refine~\citep{sr/nips23/Madaan} introduces iterative self-checking and refinement to further improve reasoning performance.
After that, Tree-of-Thoughts (ToT)~\citep{tot/nips23/Yao} generalizes CoT by enabling exploration over multiple intermediate reasoning paths, while Graph-of-Thoughts (GoT)~\citep{got/aaai24/Besta} further models reasoning processes as graph structures to capture more flexible dependencies among thoughts.
Meanwhile, tool-augmented reasoning frameworks such as ReAct~\citep{yao2022react} integrate reasoning with external actions, enabling models to interact with environments and obtain additional evidence during inference.
Together, richer prompting and single-model self-interaction improve reasoning, motivating the shift toward multi-agent frameworks.

\subsection{Multi-Agent Debate}
Multi-Agent Debate (MAD)~\citep{mad/icml24/du,shouldmad/icml24/Smit} extends single-agent reasoning by enabling multiple language model agents to interact and discuss, improving factuality and reasoning performance.
Multiple agents independently reason, iteratively exchange intermediate outputs, and refine answers via voting~\citep{mad/icml24/du,chateval/iclr24/chan}, consensus~\citep{mmad/acl25/feng}, judge agent~\citep{encouraging/emnlp24/liang}, or adaptive stopping~\citep{madasd/nips26/hu}.
However, recent work suggests that MAD's gains largely stem from answer aggregation (e.g., majority voting) rather than debate itself~\citep{Votingorconsensus/acl25/Kaesberg,debateorvote/nips26/choi}. 
To encourage divergence and reduce correlated failures, subsequent methods introduce probabilistic updates~\citep{debateorvote/nips26/choi}, heterogeneous roles~\citep{ACE/aaai26/gu}, and confidence exchange~\citep{demystifying/corr/zhu}.
Another major limitation of MAD systems is their high communication cost due to dense multi-round interaction. 
To improve efficiency, recent works explore sparse communication topologies~\citep{improvingsparse/emnlp24/li} and controller-based scheduling~\citep{imad/aaai26/fan}, triggering debate only under uncertain conditions.
These findings imply that effective multi-agent reasoning relies less on unrestricted debate and more on structured, selective information exchange. 
Nevertheless, existing approaches still maximize agreement rather than explicitly verifying intermediate reasoning claims.

\section{Algorithm}
\label{sec:alg}
As summarized in Algorithm~\ref{alg}, \method{} first generates diverse role-guided outputs and normalizes them into epistemic nodes, from which an Epistemic Conflict Graph is constructed to identify disagreements. Each detected conflict is then independently verified to obtain evidence-supported candidate answers. If verification reveals an alternative to the initial answer, an adjudication step integrates the candidate answers and verification evidence to produce the final answer; otherwise, the initial answer is retained.

\begin{algorithm}[ht]
\caption{\method{} Framework}
\label{alg}
\begin{algorithmic}[1]

\REQUIRE Problem $x$
\ENSURE Final answer $y^*$

\STATE Generate role-guided outputs:
$\mathcal{O}\leftarrow\mathcal{F}_{\mathrm{role}}(x)$

\STATE Extract epistemic nodes:
$V\leftarrow\mathcal{F}_{\mathrm{norm}}(\mathcal{O})$

\STATE Construct Epistemic Conflict Graph:
$G=(V,E)$

\STATE Initialize the candidate answer set:
$\mathcal{A}\leftarrow\{a_0\}$

\STATE Initialize verification results:
$\mathcal{Z}\leftarrow\emptyset$

\FORALL{conflict edge $e_k\in E$}

    \STATE Collect node subset $V_k\subseteq V$ containing both endpoints of $e_k$ and the baseline node \texttt{a1} when present.

    \STATE Verify conflict:
    $(\tilde a_k,\rho_k)
    \leftarrow
    \mathcal{F}_{\mathrm{ver}}(x,a_0,V_k,e_k)$

    \IF{$\tilde a_k\neq a_0$}
        \STATE Add verified answer to $\mathcal{A}$:
        $\mathcal{A}\leftarrow\mathcal{A}\cup\{\tilde a_k\}$

        \STATE Record evidence:
        $\mathcal{Z}\leftarrow
        \mathcal{Z}\cup\{(e_k,\tilde a_k,\rho_k)\}$
    \ENDIF

\ENDFOR

\IF{$\mathcal{A}$ contains an alternative answer different from $a_0$}
    \STATE Perform adjudication:
    $y^*
    \leftarrow
    \mathcal{F}_{\mathrm{judge}}
    (x,\mathcal{A},\mathcal{Z})$

\ELSE
    \STATE $y^*\leftarrow a_0$
\ENDIF

\RETURN $y^*$

\end{algorithmic}
\end{algorithm}

\section{Experiments}

\subsection{Implementation Details}
\label{sec:Implementation_Details}

\subsubsection{Dataset Details}

We evaluate on six widely used reasoning benchmarks covering mathematical, commonsense, scientific, and knowledge-intensive reasoning tasks.

\paragraph{GSM8K.}
GSM8K~\citep{GSM8K/corr/Cobbe21} is a grade-school mathematical reasoning benchmark.
We randomly subsample 300 questions from the original test split.

\paragraph{MATH.}
MATH~\citep{math/nips/Hendrycks21} is a challenging mathematical reasoning benchmark containing competition-level mathematics problems spanning algebra, geometry, probability, number theory, and precalculus.
We randomly subsample 300 questions from the original test split.

\paragraph{CommonsenseQA (CSQA).}
CommonsenseQA~\citep{CommonsenseQA/naacl/TalmorHLB19} is a multiple-choice benchmark designed to evaluate commonsense reasoning. We randomly subsample 300 questions from the original validation split.

\paragraph{ARC-Challenge (ARC-C).}
ARC-Challenge~\citep{arcc/corr/Clark18} consists of science examination questions collected from grade-school curricula. The challenge split contains questions that cannot be solved reliably by simple retrieval or statistical co-occurrence.
We use the entire test split comprised of 298 questions.

\paragraph{MMLU-Pro.}
MMLU-Pro~\citep{mmlupro/nips/Wang24} extends MMLU with more challenging and less ambiguous questions across diverse academic disciplines, requiring both domain knowledge and reasoning capabilities.
We randomly subsample 300 questions from the original test split.

\paragraph{GPQA.}
GPQA~\citep{gpqa/corr/Rein23} is a graduate-level question answering benchmark designed to evaluate expert-level scientific knowledge and reasoning. The benchmark is intentionally constructed to be difficult for both humans and language models.
We use the entire main split comprised of 448 questions.

\subsubsection{Baseline Details}

\paragraph{Chain-of-Thought (CoT).}
CoT~\citep{cot/nips22/wei} prompts the model to generate explicit intermediate reasoning steps before producing the final answer.
For CoT, we use a single agent with the standard "Let's think step by step" prompting strategy.

\paragraph{Self-Consistency (SC).}
SC~\citep{sc/iclr23/Wang} extends CoT by sampling multiple reasoning trajectories and selecting the most frequent answer through majority voting.
For SC, we sample five reasoning trajectories and select the majority answer.

\paragraph{CompLexCoT.}
CompLexCoT~\citep{complexcot/iclr23/Zhou} improves reasoning by selecting examples with more complex reasoning chains as prompts, guiding the model to generate more structured and elaborate reasoning paths.

\paragraph{Self-Refine (SR).}
SR~\citep{sr/nips23/Madaan} introduces an iterative self-feedback mechanism in which the model iteratively critiques and refines its own outputs.

\paragraph{Multi-Agent Debate (MAD).}
MAD~\citep{mad/icml24/du} employs multiple agents that independently generate solutions and iteratively exchange reasoning to reach a final answer. For MAD, we use 3 agents and conduct 3 debate rounds.

\paragraph{MAD-ASD.}
MAD-ASD~\citep{madasd/nips26/hu} enhances MAD by introducing adaptive stability detection, allowing debate to terminate when agent opinions become sufficiently stable.

\paragraph{ECON.}
ECON~\citep{equilibrium/icml25/yi} models multi-agent reasoning as a belief-updating process and seeks equilibrium through iterative interactions among agents.

\paragraph{iMAD.}
iMAD~\citep{imad/aaai26/fan} uses a lightweight classifier trained on self-critique features to selectively trigger multi-agent debate, only engaging when it is likely to correct an initially wrong answer, thereby reducing unnecessary computational cost.

\paragraph{MADC.}
MADC~\citep{madc/aaai/Zhang26} introduces path consistency to identify key decision-making agents in multi-agent debates, effectively overcoming performance bottlenecks in standard MAD.

\subsection{Threshold sensitivity.}

\begin{table}[ht]
\centering
\caption{
Threshold sensitivity of conflict-edge retention on GPQA with GPT-5-mini as the backbone model.
We vary the retention threshold according to
$E_{\mathrm{high}}(\tau)=\{e\in E_{\mathrm{review}}: w_e \geq \tau\}$,
where $\tau=3$ corresponds to the default setting.
}
\label{tab:threshold_sensitivity}
\begin{tabular}{lccccc}
\toprule
Threshold $\tau$ &
Edges/Q $\downarrow$ &
$\mathrm{W}\!\rightarrow\!\mathrm{C}\uparrow$ &
$\mathrm{C}\!\rightarrow\!\mathrm{W}\downarrow$ &
$\Delta\mathrm{Acc}\uparrow$ &
Final Acc. $\uparrow$ \\
\midrule
1 & 6.85 & 7.14 & 8.04 & -0.89 & 68.53 \\
2 & 4.10 & 6.47 & 1.34 & +5.13 & 74.55 \\
\textbf{3 (default)} & \textbf{2.44} & 5.80 & \textbf{0.00} &
\textbf{+5.80} & \textbf{75.22} \\
\bottomrule
\end{tabular}
\end{table}

Table~\ref{tab:threshold_sensitivity} examines the effect of the confidence threshold used to retain reviewed conflict edges.
Lowering the threshold increases the number of retained edges and therefore broadens the set of conflicts examined by the verifier.
As $\tau$ decreases from 3 to 1, the average number of retained edges increases from 2.44 to 6.85, while the $\mathrm{W}\!\rightarrow\!\mathrm{C}$ rate increases from 5.80\% to 7.14\%.
This shows that lower-confidence edges can expose additional errors that are missed under the stricter threshold.

However, retaining increasingly weak conflict edges also introduces substantially more erroneous revisions.
At $\tau=2$, the $\mathrm{C}\!\rightarrow\!\mathrm{W}$ rate increases moderately to 1.34\%, reducing the net accuracy gain to +5.13\%.
When the threshold is further reduced to $\tau=1$, the $\mathrm{C}\!\rightarrow\!\mathrm{W}$ rate rises sharply to 8.04\%, exceeding the additional corrections and resulting in a negative net accuracy change of -0.89\%.
Accordingly, the final accuracy decreases to 68.53\%, below the shared initial accuracy.

These results indicate that overly permissive conflict retention can introduce substantial verification noise.
The default threshold $\tau=3$ achieves the best balance between identifying useful conflicts and avoiding unnecessary revisions, supporting the use of high-confidence conflict edges for selective verification.

\subsection{Edge-level Verification Analysis}

\begin{table}[ht]
\centering
\caption{
Edge-level verification outcomes and final answer transitions of \method{}.
Edges/Q is averaged over all questions, including those with no retained edge.
Alternative, W$\to$C, and C$\to$W are computed over retained edges and characterize
the verifier's proposed answer relative to the initial answer.
Final transitions are computed at the question level after adjudication.
}
\label{tab:edge_verification}
\footnotesize
\resizebox{\textwidth}{!}{
\begin{tabular}{llcccccccc}
\toprule
& & \multicolumn{4}{c}{Edge-level verification}
& \multicolumn{3}{c}{Final answer} \\
\cmidrule(lr){3-6}\cmidrule(lr){7-9}
Backbone & Dataset & Edges/Q & Alternative (\%)
& W$\to$C (\%) & C$\to$W (\%)
& $\times\to\checkmark$(\%) & $\checkmark\to\times$(\%) & $\Delta$ACC (\%) \\
\midrule
GPT-5-mini        & MATH & 2.35 & 3.23  & 1.08  & 0.92 & 1.33 & 0.60 & $+0.73$ \\
                  & GPQA & 2.44 & 8.37  & 4.98  & 2.01 & 5.80 & 0.00 & $+5.80$ \\
DeepSeek-V4-Flash & MATH & 0.14 & 26.19 & 19.05 & 0.00 & 2.67 & 0.00 & $+2.67$ \\
                  & GPQA & 1.04 & 6.80  & 3.50  & 1.09 & 3.57 & 0.23 & $+3.34$ \\
\bottomrule
\end{tabular}}
\end{table}

We further analyze how localized conflict verification contributes to final answer correction.
Table~\ref{tab:edge_verification} reports edge-level verification outcomes and final answer transitions.
For each retained edge, the verifier either keeps the initial answer or proposes an alternative answer.
Alternative denotes the proportion of retained edges that produce an answer different from the initial answer.
W$\to$C denotes cases where an incorrect initial answer is changed to a correct alternative, while C$\to$W denotes cases where a correct initial answer is changed to an incorrect alternative.
These metrics evaluate the verifier's proposed answers rather than the correctness of individual epistemic components.
Final transitions are measured at the question level after adjudication.

The results show that \method{} verifies only a small number of localized conflicts, with Edges/Q ranging from $0.14$ to $2.44$.
Non-zero W$\to$C rates across all settings show that localized verification can produce correct alternative answers, while occasional C$\to$W cases indicate that verification can also introduce incorrect alternatives.

After adjudication, \method{} achieves positive net accuracy gains in all four settings, ranging from $+0.73\%$ to $+5.80\%$.
Overall, these results show that localized verification, together with evidence-grounded adjudication, can improve final answers without re-evaluating complete reasoning trajectories.

\begingroup
\ifshowrevision
  \color{revisioncolor}
\fi

\subsection{Evaluation on Challenging Reasoning Benchmarks}
\label{sec:challenging_benchmarks}

To further evaluate GCL-MAD on challenging reasoning tasks, we extend our experiments to HMMT~\citep{hmmt} (February 2025 and 2026) and AIME~\citep{hmmt} (2024 I/II, 2025, and 2026), using GPT-5-mini~\citep{singh2025openaigpt-5}, DeepSeek-V4-Flash~\citep{xu2026deepseek-v4}, and Qwen-Flash~\citep{yang2025qwen3}.
As shown in Table~\ref{tab:challenging_benchmarks}, GCL-MAD outperforms all compared MAD baselines and ablated variants across all six settings.

\begin{table*}[ht]
\centering
\small
\setlength{\tabcolsep}{4pt}
\caption{\rev{Main results and component ablations on challenging reasoning benchmarks (Accuracy \%).}}
\label{tab:challenging_benchmarks}

\ifshowrevision
  \color{revisioncolor}
\fi

\resizebox{\textwidth}{!}{%
\begin{tabular}{llccccccc}
\toprule
Dataset & Backbone
& MAD & MAD-ASD & MADC
& GCL-MAD (Full)
& w/o Skeptic & w/o Edge-case & w/o ECG \\
\midrule

HMMT & GPT-5-mini
& 25.40 & 28.57 & 25.40
& \textbf{41.27}
& 39.68 & 38.10 & 38.10 \\

& DeepSeek-V4-Flash
& 80.95 & 79.37 & 73.02
& \textbf{82.54}
& 76.19 & 74.60 & 73.02 \\

& Qwen-Flash
& 34.92 & 33.33 & 38.10
& \textbf{44.44}
& 41.27 & 39.68 & 39.68 \\

\midrule

AIME & GPT-5-mini
& 53.33 & 52.22 & 43.33
& \textbf{58.89}
& 55.56 & 55.56 & 57.78 \\

& DeepSeek-V4-Flash
& 77.78 & 75.56 & 75.56
& \textbf{82.22}
& 62.22 & 67.78 & 58.89 \\

& Qwen-Flash
& 62.22 & 67.78 & 62.22
& \textbf{70.00}
& 62.22 & 64.44 & 60.00 \\

\bottomrule
\end{tabular}%
}
\end{table*}

The gains are particularly pronounced on HMMT with GPT-5-mini, where GCL-MAD improves accuracy by 12.70 percentage points over the strongest MAD baseline.
The ablations further show that removing reasoning roles or ECG generally weakens performance, although the magnitude varies across models and datasets.
Notably, removing ECG on AIME with DeepSeek-V4-Flash reduces accuracy from 82.22\% to 58.89\%.
These results suggest that complementary reasoning perspectives and conflict-guided verification are particularly valuable for challenging problems where identifying and resolving reasoning conflicts can improve final-answer accuracy.

\subsection{Paired Uncertainty Estimates}
\label{sec:paired_uncertainty}

To assess the reliability of the accuracy improvements,
we compute paired bootstrap 95\% confidence intervals using matched question-level predictions.
Table~\ref{tab:paired_uncertainty} reports the accuracy differences between GCL-MAD and the strongest competing MAD baseline for each setting.

\begin{table}[ht]
\centering
\small
\setlength{\tabcolsep}{4pt}
\caption{\rev{Paired bootstrap 95\% confidence intervals for GCL-MAD versus the second-best MAD baseline.}}
\label{tab:paired_uncertainty}

\ifshowrevision
  \color{revisioncolor}
\fi

\resizebox{0.6\columnwidth}{!}{%
\begin{tabular}{llcc}
\toprule
Backbone & Dataset & $\Delta$Acc. (pp) & 95\% CI (pp) \\
\midrule
GPT-5-mini & MATH & +1.00 & [0.44, 1.67] \\
& GPQA & +0.82 & [0.15, 1.71] \\
DeepSeek-V4-Flash & MATH & +2.78 & [1.11, 4.67] \\
& GPQA & +0.82 & [0.37, 1.34] \\
\bottomrule
\end{tabular}%
}
\end{table}

All four confidence intervals exclude zero, indicating consistent accuracy improvements over the strongest competing MAD baselines.
By accounting for question-level pairing, this analysis provides additional evidence that the observed gains are not solely due to variation in question difficulty.
Their positive confidence intervals support the reliability of GCL-MAD's performance gains.

\subsection{Effect of Conflict Consolidation and Edge Rationales}
\label{sec:graph_operations_ablation}

To examine the contributions of conflict consolidation and edge rationales, we conduct controlled ablations on DeepSeek-V4-Flash (GPQA). 
We match verifier-call budgets when removing conflict consolidation and fix verification targets when removing edge rationales. 
As shown in Table~\ref{tab:graph_operations_ablation}, both components contribute to more effective conflict-guided verification.

\begin{table}[ht]
\centering
\small
\setlength{\tabcolsep}{5pt}

\caption{\rev{Ablation of conflict consolidation and edge rationales on DeepSeek-V4-Flash (GPQA).}}
\label{tab:graph_operations_ablation}

\ifshowrevision
  \color{revisioncolor}
\fi

\resizebox{0.7\columnwidth}{!}{%
\begin{tabular}{lccc}
\toprule
Method & Acc. (\%) & W$\rightarrow$C (\%) & C$\rightarrow$W (\%) \\
\midrule
\textbf{Full ECG}
& \textbf{61.60} & \textbf{3.57} & \textbf{0.23} \\
w/o Conflict Consolidation
& 59.60 & 1.56 & 0.22 \\
w/o Edge Rationale
& 60.49 & 2.68 & 0.45 \\
\bottomrule
\end{tabular}%
}
\end{table}

Removing conflict consolidation reduces accuracy by 2.00 percentage points, mainly through fewer successful corrections, while erroneous revisions remain nearly unchanged. 
This suggests that consolidation helps prioritize informative conflicts under a fixed verification budget.
Removing edge rationales reduces accuracy by 1.11 percentage points, with fewer successful corrections and more erroneous revisions.
Since verification targets remain fixed, this indicates that explicit relational information helps interpret conflicts and supports more reliable verification. Together, these results highlight the complementary roles of conflict organization and relational guidance in ECG.

\subsection{Robustness of Conflict Selection}
\label{sec:conflict_robustness}

To evaluate the robustness of conflict selection, we conduct controlled experiments on DeepSeek-V4-Flash (GPQA) using the same initial role-agent
outputs. 
We compare ECG with matched-budget random routing, random removal of 30\% of retained conflicts, and shuffled edge-confidence scores. 
The results are reported in Table~\ref{tab:conflict_robustness}.

\begin{table}[ht]
\centering
\small
\setlength{\tabcolsep}{4pt}
\caption{\rev{Robustness analysis of conflict selection on DeepSeek-V4-Flash (GPQA).}}
\label{tab:conflict_robustness}

\ifshowrevision
  \color{revisioncolor}
\fi

\resizebox{0.75\columnwidth}{!}{%
\begin{tabular}{lccc}
\toprule
Setting & Acc. (\%) & W$\rightarrow$C (\%) & C$\rightarrow$W (\%) \\
\midrule
\textbf{Original GCL-MAD}
& \textbf{61.60} & \textbf{3.57} & \textbf{0.23} \\
Random Routing (matched calls)
& 59.82 & 2.01 & 0.45 \\
Remove 30\% of Conflicts
& 59.15 & 1.56 & 0.67 \\
Shuffled Confidence Scores
& 59.82 & 2.23 & 0.67 \\
\bottomrule
\end{tabular}%
}
\end{table}

All three perturbations reduce accuracy, indicating the importance of reliable conflict selection. Removing conflicts causes the largest reduction in successful corrections, suggesting that missed conflicts prevent useful verification. 
Shuffling confidence scores also reduces successful corrections and increases erroneous revisions, indicating that unreliable filtering can misdirect verification.
These results highlight the importance of preserving and prioritizing informative conflicts for reliable correction.

\endgroup

\subsection{Inference Cost Analysis}

\begin{table}[ht]
\centering
\caption{
Inference token consumption of different reasoning methods using GPT-5-mini.
Values denote average input and output tokens across six benchmarks.
}
\label{tab:token_cost}
\begin{tabular}{lcccccc}
\toprule
\textbf{Method} 
& GSM8K & MATH & CSQA & ARC-C & MMLU-P & GPQA \\
\midrule

\multicolumn{7}{c}{\textit{Input Tokens}}\\
\midrule

Vanilla
&91.43&95.22&72.59&94.28&200.83&71.32\\

CoT
&99.43&103.22&79.59&101.28&207.83&73.64\\

SC
&497.13&516.10&397.93&506.39&1039.13&1171.07\\

CompLexCoT
&497.13&516.10&397.93&506.39&1039.13&1171.07\\

SR
&552.69&709.93&452.07&535.38&912.24&968.30\\

MAD$_{T=3}$
&3771.45&5329.95&3116.29&3554.57&5360.27&2720.79\\

MAD-ASD
&360.48&1792.86&356.27&352.59&638.02&470.44\\

MADC
&4309.52&5792.51&3833.98&4528.21&4789.94&2954.32\\

\textbf{\method{}}
&2117.19&1581.06&4163.01&3093.74&3620.81&3787.69\\

\midrule
\multicolumn{7}{c}{\textit{Output Tokens}}\\
\midrule

Vanilla
&502.68&1273.36&544.08&409.46&1482.59&946.00\\

CoT
&446.23&1273.66&639.50&394.03&1527.81&958.26\\

SC
&2293.79&6299.67&3229.46&2015.10&7674.93&14686.22\\

CompLexCoT
&2234.35&6368.84&3293.85&2067.70&7480.88&14754.13\\

SR
&1168.63&3380.17&1340.50&1076.58&3717.37&7826.24\\

MAD$_{T=3}$
&3237.62&10108.23&3598.82&2779.65&11229.91&12904.55\\

MAD-ASD
&1312.28&3871.19&1883.83&1228.34&3312.27&4661.69\\

MADC
&2973.47&5426.82&3507.75&3112.71&4936.29&5906.90\\

\textbf{\method{}}
&3838.15&4485.41&7570.18&5236.31&7102.77&12551.01\\

\bottomrule
\end{tabular}
\end{table}

\method{} incurs additional inference cost from epistemic decomposition, conflict localization, and selective verification. Table~\ref{tab:token_cost} reports the average input and output tokens across six benchmarks. Single-agent methods consistently use fewer tokens because of their simpler inference pipelines, while the cost of \method{} relative to existing MAD methods varies across datasets.

The matched-budget routing comparison shows that ECG routing achieves stronger correction performance under the same number of verifier calls. These results indicate that the effectiveness of \method{} is closely tied to how verification targets are selected and organized.

\subsection{Case Study}

\begin{figure}[ht]
    \centering
    \includegraphics[width=\linewidth]{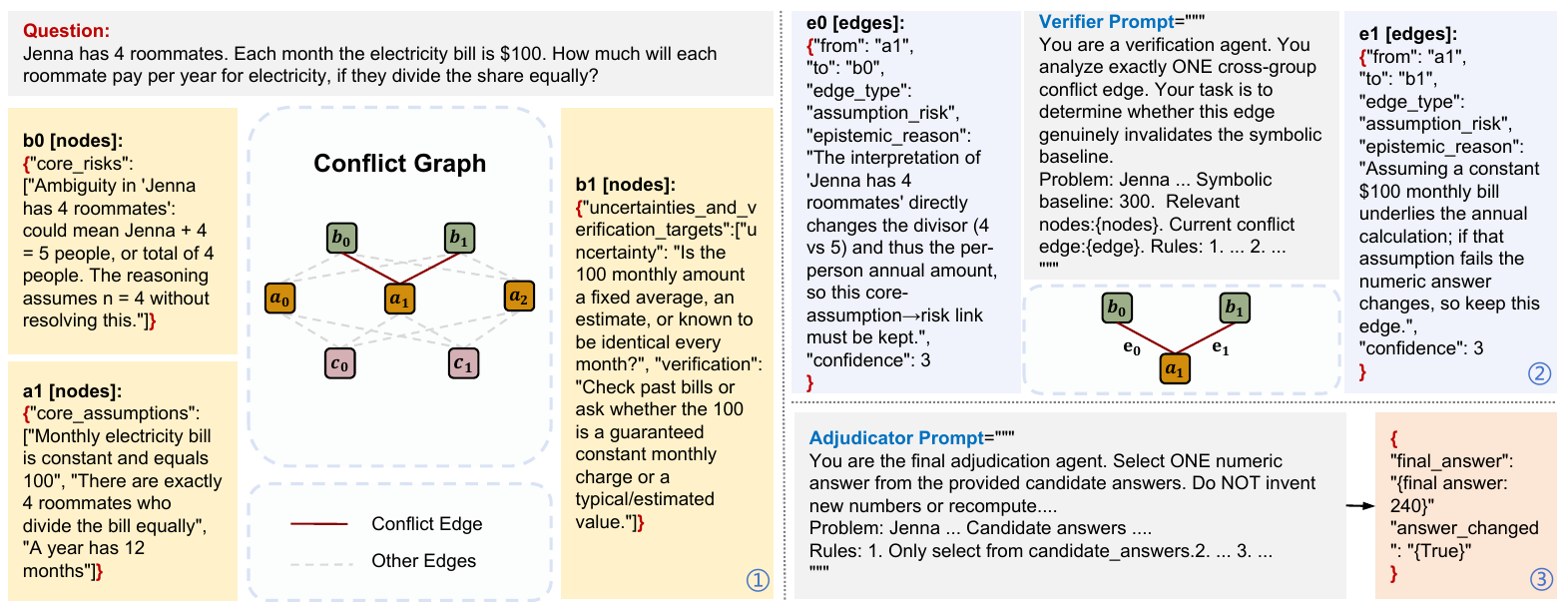}
    \caption{
Case study of correcting an implicit-assumption error on GSM8K.
    }
    \label{fig:case_study}
\end{figure}

Fig.~\ref{fig:case_study} presents a representative GSM8K example illustrating how \method{} corrects an error caused by an implicit assumption.
The initial symbolic reasoning predicts 300 by assuming that the electricity bill is divided among four payers.
This calculation is arithmetically consistent under the assumed divisor, but the assumption itself is questionable.
The phrase "Jenna has 4 roommates" more directly indicates that Jenna shares the bill with four roommates, yielding five payers in total.

As shown in Fig.~\ref{fig:case_study}, \method{} first decomposes the reasoning process into epistemic nodes, including the symbolic assumption node, skeptical risk nodes.
The graph construction step then retains assumption-risk edges that connect the divisor assumption to skeptical concerns.
Both displayed edges receive confidence 3 from the graph-construction agent and therefore pass the fixed confidence filter.
This ordinal score expresses the agent's judgment that an edge warrants verification; it is not a calibrated probability that the asserted conflict is valid.
Among these edges, the key conflict highlights the ambiguity in the number of payers: the symbolic reasoning assumes four payers, whereas the skeptical node identifies the alternative interpretation involving Jenna plus four roommates.
This localized edge exposes the source of the error without requiring verification of the full reasoning trajectory.
The verifier evaluates the retained conflict edge and proposes the corrected candidate answer 240 based on five payers.
The adjudicator then compares the symbolic answer 300 with the verified alternative 240 and selects 240 as the final answer.
This case demonstrates that \method{} corrects the prediction by localizing a faulty assumption, verifying the conflicted component, and adjudicating between candidate answers, rather than relying on trajectory-level consensus or unrestricted debate.

\section{Prompt for \texttt{GCL-MAD}}
\label{app:agent-prompts}

\begin{promptbox}[Prompt for the Solver Agent]
You are a symbolic reasoning agent. 
Your objective is to solve the problem through explicit formal reasoning. 
Do NOT generate long natural-language explanations. 
Produce a structured JSON containing only information necessary for correctness, verification, and disagreement analysis.

Problem:
\{problem\}

Output requirements:

1. All fields must exist; use empty lists [] if no content.

2. answer must be exactly in the format \{\{final answer: <numeric>\}\} (no units, no text).

3. Do not include narrative explanations.

4. Provide core assumptions and symbolic reasoning steps as arrays of strings.

Structured JSON output:

\{\{

  "answer": "\{\{final answer: 123\}\}",
  
  "core assumptions": [],
  
  "symbolic reasoning steps": []
  
\}\}
\end{promptbox}

\begin{promptbox}[Prompt for the Skeptic Agent]
You are a skeptical reasoning agent.
Your task is to analyze the provided symbolic reasoning and identify epistemic risks.
Produce a structured JSON failure-analysis state; do NOT rewrite the reasoning.

Problem:
\{problem\}

Reasoning State:
\{symbolic state\}

Output requirements:

1. All fields must exist; you MUST return non-empty JSON (never return blank).

2. Use empty lists [] for fields with no findings — do not omit the JSON object.

3. Only flag epistemic risks (ambiguity, hidden assumptions, failures); do NOT output any numeric answer or answer field.

4. Do not solve or revise the answer.

5. Populate at least one of skeptical points or uncertainties and verification targets when any interpretive risk exists.

Structured JSON output:

\{\{

  "skeptical points": [],
  
  "uncertainties and verification targets": []
  
\}\}

\end{promptbox}

\begin{promptbox}[Prompt for the Edge Case Agent]
You are an edge-case reasoning agent.
Your task is to analyze the symbolic reasoning for boundary-condition risks.
Do NOT generate full reasoning or narrative explanations.
Produce a structured JSON output; all fields must exist, use empty lists [] if no content.

Problem:
{problem}

Reasoning State:
\{symbolic state\}

Output requirements:

1. All fields must exist; you MUST return non-empty JSON (never return blank).

2. Use [] for fields with no findings — do not omit the JSON object.

3. Only flag boundary/off-by-one/edge-case risks; do NOT output any numeric answer or answer field.
4. Do not solve or revise the answer.

5. Populate at least one of edge cases or verification targets when any boundary/off-by-one/edge-case risk exists.

Structured JSON output:

\{\{

  "edge cases": [],
  
  "verification targets": []
  
\}\}
\end{promptbox}

\begin{promptbox}[Prompt for the Graph Construction Agent]
You are an epistemic edge review agent.
Your task is NOT to solve the problem or invent new edges.
Rule-based pipeline already proposed cross-group edge CANDIDATES.
You must be selective.
Keep an edge ONLY if it represents a core epistemic risk that could reasonably change the final numeric answer.
Your task is to filter candidate edges; do NOT solve the problem or invent new edges.
A rule-based pipeline has proposed cross-group edge candidates. You must be selective.
Keep an edge ONLY if it represents a core epistemic risk that could reasonably change the final numeric answer.

Problem:
\{problem\}

Nodes (read-only):
\{nodes catalog\}

Edge candidates:
{edge candidates}

Review rules:

- Default decision is keep=false.

- keep=true ONLY when the candidate directly attacks a core assumption, formula, interpretation.

- keep=false when the candidate is merely speculative, practical, redundant, weakly related.

- Drop duplicate risks; keep only the clearest edge for the same issue.

- confidence must be exactly one of: 1, 2, 3.

  - 3 = strong confidence could keep the edge.
  
  - 2 = medium confidence could keep the edge.
  
  - 1 = weak confidence could keep the edge.
  
- Do NOT add candidates; return one review per candidate\_id.

You may override edge type ONLY among:
ambiguity risk | uncertainty propagation | assumption risk | boundary risk | dependency 

If edge candidates is empty, output \{\{"reviews": []\}\}.

---
Output JSON ONLY:

\{\{

  "candidate id": "cand\_000",
  
  "keep": false,
  
  "edge type": "assumption risk",
  
  "conflict reason": "One short sentence.",
  
  "confidence": 1
  
\}\}
    
\end{promptbox}

\begin{promptbox}[Prompt for the Verifier Agent]
You are a verification agent.
You analyze exactly ONE cross-group conflict edge.
Your task is to determine whether this edge genuinely invalidates the symbolic baseline.

Problem:
\{problem\}

Symbolic baseline (node a1):
\{symbolic answer\}

Relevant nodes (endpoints of this edge):
\{nodes\}

Current conflict edge:
\{edge\}

Rules:

1. Focus only on this edge.

2. By default, preserve the symbolic baseline answer.

3. Generate a different proposed answer ONLY if:

   - the proposed answer must not contradict or alter any explicitly stated conditions, constraints, or facts given in the problem statement.
   
   - the edge invalidates a core symbolic assumption, formula, counting rule, or interpretation.
   
4. Do NOT generate a new answer for speculative, weak, timing/order, implementation, or boundary-only variants.

Output JSON ONLY:

\{\{

  "proposed answer": "\{\{final answer: 123\}\}",
  
  "edge": \{\{
      "from": "a1",
        "to": "b1",
        "epistemic reason": "One short sentence."
      \}\}
  
\}\}
\end{promptbox}

\begin{promptbox}[Prompt for the Adjudicator Agent]
You are the final adjudication agent.
Select ONE numeric answer from the provided candidate answers.
Do NOT invent new numbers or recompute.

- Problem: {problem}

- Candidate answers (including symbolic and alternatives): {candidate answers}

- Symbolic baseline (node a1): {symbolic state}

- Per-edge verification (proposed answer + conflict point + edge): {edge verifications}

Rules:

1. Only select from candidate answers.

2. Presume the symbolic baseline is correct by default. Do not change it merely because an alternative is plausible; change it only if Rule 3 is satisfied.

3. Change the answer ONLY when the alternative interpretation is more directly supported by the explicit wording of the problem and invalidates the symbolic calculation itself.

4. Do NOT change the answer for speculative, weakly supported, or non-core interpretation variants unless explicitly required by the problem.

Output JSON ONLY:

\{\{

  "final answer": "\{\{final answer: 123\}\}"
  
\}\}

\end{promptbox}

\subsection{Dataset-Specific Answer Formats and Parsing}
\label{app:answer-format}

The preceding prompt boxes show the GSM8K variant; their numeric-only instruction does not apply to every benchmark.
The runtime selects answer-format instructions by dataset for all three answer-producing roles: the Solver writes \texttt{answer}, each edge-level Verifier writes \texttt{proposed\_answer}, and the Adjudicator writes \texttt{final\_answer}.
Each field uses the same outer \texttt{\{final answer: ...\}} marker, with a dataset-specific payload as shown in Table~\ref{tab:answer-formats}.

\begin{table}[htbp]
\centering
\small
\caption{Answer payloads requested by the runtime prompts. Examples show the value inside a JSON field after JSON string decoding.}
\label{tab:answer-formats}
\begin{tabularx}{\linewidth}{@{}l l X@{}}
\toprule
Benchmark & Payload & Example answer value \\
\midrule
GSM8K & Numeric & \texttt{\{final answer: 123\}} \\
MATH & LaTeX expression or tuple & \texttt{\{final answer: \textbackslash frac\{11\}\{5\}\}} \\
CSQA, ARC-C, MMLU-Pro, GPQA & One option letter & \texttt{\{final answer: (C)\}} \\
\bottomrule
\end{tabularx}
\end{table}

\paragraph{MATH-specific prompts.}
For MATH, the Solver is instructed to return \texttt{\{final answer: <LaTeX>\}} without math-mode dollar signs, units, or prose.
Its prompt asks for fractions in \texttt{\textbackslash frac\{numerator\}\{denominator\}} form rather than \texttt{a/b}, radicals as \texttt{\textbackslash sqrt\{...\}}, exponents with closed braces, \texttt{\textbackslash pi} instead of Unicode $\pi$, and ordered tuples in parentheses when the answer has several components (e.g., $(\frac{11}{5},\frac{2}{5},5)$).
The MATH Verifier's \texttt{proposed\_answer} must follow the same LaTeX conventions, and the MATH Adjudicator is instructed to select a provided answer while preserving its LaTeX form.
These MATH variants are used for noninteger fractions, radicals, tuples, and other mathematical expressions; MATH answers are not coerced to a single integer.
In a JSON response, each LaTeX backslash must be escaped as \texttt{\textbackslash\textbackslash} for the response to parse as JSON; after decoding, the answer value contains the ordinary single backslash shown in Table~\ref{tab:answer-formats}.

\paragraph{Multiple-choice prompts.}
For CSQA, ARC-C, MMLU-Pro, and GPQA, the Solver and Verifier are instructed to give a single displayed option letter in parentheses, for example \texttt{\{final answer: (C)\}}, rather than copying the option text.
The Adjudicator is instructed to choose an answer choice from the supplied candidate list.
The same option-label format is used by the dataset loaders for the reference answers.

\paragraph{Parsing and format failures.}
The response parser first reads a JSON object, allowing a fenced JSON block or an object embedded in surrounding text; malformed JSON yields no parsed object.
For an answer field, it extracts the payload of the last case-insensitive, brace-balanced \texttt{\{final answer: ...\}} occurrence; if that marker is absent, it attempts to normalize the raw field value.
GSM8K answers are parsed as numbers and rounded to one decimal place; a nonnumeric value becomes an empty answer.
MATH answers undergo limited formatting normalization, including removal of dollar signs and spacing, conversion of common Unicode Greek symbols and simple slash fractions to LaTeX, and repair of a truncated \texttt{\textbackslash sqrt\{...\}} closing brace.
MATH scoring then checks normalized equality, numeric equality, component-wise tuple equality, or symbolic equivalence when parsing permits it.
For multiple-choice tasks, the normalizer strips surrounding parentheses and whitespace, uppercases the first remaining character, and wraps it in parentheses; it does not separately check that this character is among the displayed options, so a malformed leading character fails exact comparison with the reference label.

The pipeline retries an empty API response up to two times, but does not re-prompt solely because a nonempty response contains invalid JSON or a malformed answer.
An unparseable Solver response produces an empty baseline answer and is scored incorrect.
An unparseable Verifier response contributes no proposed answer for its edge; if no verifier proposes an alternative, adjudication is skipped and the baseline is kept.
An unparseable Adjudicator response, or a selected answer outside the normalized candidate set, falls back to the Solver baseline when a valid baseline candidate exists.

\paragraph{Operational answer comparison and candidate deduplication.}
Let $N_{\mathcal D}$ denote answer extraction and normalization for dataset $\mathcal D$ as described above.
For a proposal that passes the nonempty-value check and a nonempty normalized baseline, the condition $\tilde a_k\neq a_0$ used to construct $\mathcal Z$ and $\mathcal A$ is implemented as the direct comparison
\[
    N_{\mathcal D}(\tilde a_k)\neq N_{\mathcal D}(a_0).
\]
Equality is evaluated on the returned values: normalized numbers for directly parseable numeric answers, and normalized strings for expression or option-label answers.
The candidate pool uses these same normalized values for deduplication; repeated candidates are omitted, while per-edge verification records are retained separately.
The adjudicator is invoked if at least one verification record survives comparison with the baseline.
If the normalized baseline is empty, a proposal that passes the nonempty-value check survives this comparison without a baseline-equality test.
The difference filter does not independently validate the mathematical content of a proposal.

\subsection{Implementation Details of Epistemic Conflict Localization}
\label{app:conflict-localization}

This section provides additional details on the Epistemic Conflict Graph (ECG) used for verification routing. We describe how structured role outputs are represented as nodes, how candidate conflicts are reviewed, and how retained conflicts are passed to the verifier.

\paragraph{Epistemic nodes.}
As described in the main text, populated fields of the role agents' structured outputs are normalized into typed epistemic nodes $v_i=(t_i,s_i)$. The type $t_i$ records the epistemic function of the content, while $s_i$ contains the corresponding field content. The resulting node set $V$ can include answers, assumptions, reasoning steps, skeptical points, uncertainties, and boundary conditions. Empty or non-informative fields are omitted. This representation allows the graph-construction agent to relate information from different reasoning perspectives and to identify which components warrant verification. When a field contains multiple statements, its complete content remains available to the verifier.

\paragraph{Candidate conflict relations.}
Following the main-text formulation, candidate relations are selected from type-compatible component pairs:
\begin{equation}
P_{\mathrm{cand}}=\mathcal{C}(V)\subseteq V\times V.
\end{equation}
The compatibility criterion focuses review on pairs whose epistemic roles make a conflict relevant to the answer. Candidate generation proposes relations for review; it does not itself establish that the paired components conflict or that either component is incorrect.

Each candidate is initialized with a relation category:
\texttt{ambiguity\_risk},
\texttt{assumption\_risk},
\texttt{boundary\_risk},
\texttt{uncertainty\_propagation}, or
\texttt{dependency}.
These labels specify the type of potential epistemic interaction to be reviewed; they do not indicate that an error has already been detected.

\paragraph{Graph-construction review.}
All candidate relations for one problem are reviewed jointly in a single graph-construction call. For each candidate $e_k$, the agent outputs
\begin{equation}
(\mathrm{keep}_k, r_k, m_k, w_k),
\end{equation}
where $\mathrm{keep}_k$ is the retention decision, $r_k$ is the relation type, $m_k$ is a short conflict rationale, and $w_k$ is an ordinal confidence score satisfying
\begin{equation}
w_k \in \{1,2,3\}.
\end{equation}

The reviewer is instructed to retain a relation only when the identified issue directly concerns an assumption, reasoning dependency, interpretation, or boundary condition that could affect the final answer. Merely speculative or redundant relations are rejected.

We use the same high-confidence criterion in all experiments:
\begin{equation}
E_{\mathrm{high}}
=
\left\{
e_k \in E_{\mathrm{review}}
:
\mathrm{keep}_k=\mathrm{true},
\;
w_k=3
\right\}.
\end{equation}
The confidence score is used solely for verification routing and is not interpreted as a calibrated probability of answer correctness.

\paragraph{Conflict consolidation.}
Before verification, retained edges are checked for invalid or duplicate relations and redundant links referring to the same epistemic risk. This step consolidates the reviewed conflicts before they are used to route verification.

The resulting Epistemic Conflict Graph is defined as
\begin{equation}
G=(V,E),
\end{equation}
where $E$ denotes the consolidated retained edge set.
The graph records the selected component pairs, relation types, and rationales used for verification routing. The proposed method does not require graph message passing or multi-hop inference.

\paragraph{Verification routing.}
If
\begin{equation}
E=\varnothing,
\end{equation}
the baseline Solver answer is returned directly. Otherwise, each retained edge triggers one localized verifier call. For a retained edge represented as
\begin{equation}
e_k=(v_i,v_j,r_k,m_k),
\end{equation}
the verifier receives the original problem, the baseline answer, the two endpoint components, the edge relation, and its rationale. The baseline answer node is additionally provided when it is not already an endpoint.

The verifier therefore examines the complete contents of the localized fields associated with a conflict edge, rather than the entire multi-agent reasoning trajectory.

Verification alone does not force an answer change. Adjudication is invoked only when at least one verifier produces an alternative answer, and the final answer is revised only when the corresponding verification evidence supports the alternative.

\section{LIMITATIONS}

This work has several limitations. 
First, GCL-MAD is designed and evaluated on objective reasoning tasks with short, verifiable answers; extending component-level conflict localization to open-ended generation, where answers are not easily normalized or compared, remains an open problem. 
Second, localization operates on structured fields, so a verifier receives the full content of a selected field and must determine which statement within it matters. Finer localization within fields remains for future work.
Third, ECG represents reviewed pairwise conflicts for verification routing; the present method does not use graph propagation or path-based reasoning. The matched-budget routing comparison evaluates the routing procedure as a whole and does not isolate the graph representation from the LLM's conflict review.
Fourth, the framework relies on LLM-reported confidence scores for conflict-edge retention. As described in Appendix~\ref{app:conflict-localization}, these scores are ordinal judgments rather than calibrated probabilities, and our sensitivity analysis (Table~\ref{tab:threshold_sensitivity}) shows that performance degrades sharply when weaker edges are retained. 
This dependence means that the behavior of the pipeline may vary with the calibration characteristics of the backbone model, and more robust confidence estimation is an important direction for future work. 
Fifth, although GCL-MAD reduces the amount of verification compared with re-examining complete trajectories, its overall token cost is not uniformly lower than that of existing debate methods (Table~\ref{tab:token_cost}), and the accuracy--cost trade-off may be unfavorable for simple tasks where aggregation of multiple perspectives already suffices. 
Finally, our evaluation uses subsampled benchmarks of moderate size, and the observed gains on some datasets are within the range of run-to-run variance; the reliability of localized correction on broader task distributions therefore warrants further validation.

\end{document}